\documentclass[sigconf,nonacm]{acmart}

\usepackage{booktabs}
\usepackage{multirow}
\usepackage{graphicx}
\usepackage{xcolor}
\usepackage{enumitem}
\usepackage{microtype}
\usepackage{url}
\usepackage{amsmath}

\usepackage{colortbl}

\newcommand{\matchcell}[1]{%
  \cellcolor{black!10}\textbf{#1}%
}

\definecolor{draftred}{RGB}{150,30,30}

\title{Language as an Attack Surface: Defending Multilingual RAG Against Language-Allocation Poisoning}
\author{Hongyi Cen}
\affiliation{%
  \institution{Zhejiang University}
  \city{Hangzhou}
  \country{China}}
\email{hongyicen@zju.edu.cn}

\author{Yuchen He}
\affiliation{%
  \institution{Zhejiang University}
  \city{Hangzhou}
  \country{China}}
\email{heyuchen@zju.edu.cn}

\author{Hanze Jia}
\affiliation{%
  \institution{Zhejiang University}
  \city{Hangzhou}
  \country{China}}
\email{hzjia@zju.edu.cn}

\author{Tan Tang}
\affiliation{%
  \institution{Zhejiang University}
  \city{Hangzhou}
  \country{China}}
\email{tangtan@zju.edu.cn}

\author{Yingcai Wu}
\affiliation{%
  \institution{Zhejiang University}
  \city{Hangzhou}
  \country{China}}
\email{ycwu@zju.edu.cn}

\acmConference[WWW '27]{The ACM Web Conference 2027}{May 10--14, 2027}{Dublin, Ireland}
\acmYear{2027}
\copyrightyear{2027}


\begin{document}
\begin{abstract}
Multilingual retrieval-augmented generation (RAG) integrates Web evidence across languages, but rerankers can prioritize passages written in the same language as the query. 
We investigate whether the same misinformation can exploit this preference to exert greater influence on RAG answers when distributed differently across languages.
To isolate this effect, we introduce a controlled protocol that redistributes the same misinformation across languages while keeping the poisoning budget and clean candidate pool fixed.
Across six multilingual rerankers, concentrating misinformation in the query language increases downstream attack success by up to 27.5 percentage points. 
Paired counterfactual interventions further reveal that this vulnerability already arises during evidence selection, where matching the query language can help misinformation enter the Top-$k$ passages supplied to the downstream question answering (QA) model.
Building on this diagnosis, we introduce \textsc{RAMPART}, a boundary-aware multilingual reranking framework that learns to rank multilingual poison below a clean Top-$k$ reference for each query while preserving clean ranking behavior. 
Experiments on MKQA show that \textsc{RAMPART} substantially reduces poison exposure while preserving clean QA performance, with robustness gains transferring to XOR-TyDi without further training. 
When misinformation is concentrated in the query language, \textsc{RAMPART} improves QA by up to 16.3 percentage points over the strongest evaluated baseline.
Together, these findings show how language allocation can increase the exposure and influence of misinformation, while demonstrating an effective reranking defense for multilingual RAG.
\end{abstract}


\maketitle

\section{Introduction}
\label{sec:intro}

The Web hosts factual information and misleading claims in many languages, with misinformation recurring across linguistic boundaries
\cite{Nielsen2022MuMiN,Quelle2025LostInTranslation}.
Multilingual retrieval-augmented generation (RAG) supports question answering (QA) by retrieving and integrating Web evidence across languages
\cite{Yu2021CrossLingualRetrieval,Guo2024QueryInYourTongue,Chirkova2024MultilingualRAG}.
Evidence selection determines which online claims enter the context used to answer users' questions.
When retrieved content contains conflicting or misleading information, this process can carry unreliable claims from the Web into generated answers
\cite{Wu2026ConflictAwareRAG,Ge2025CONFACT,Yu2026RetrievalCollapse}.
Reliable multilingual QA therefore requires evidence selection that preserves useful content while limiting the influence of misinformation.

\begin{figure}[t]
  \centering
  \includegraphics[width=\columnwidth]{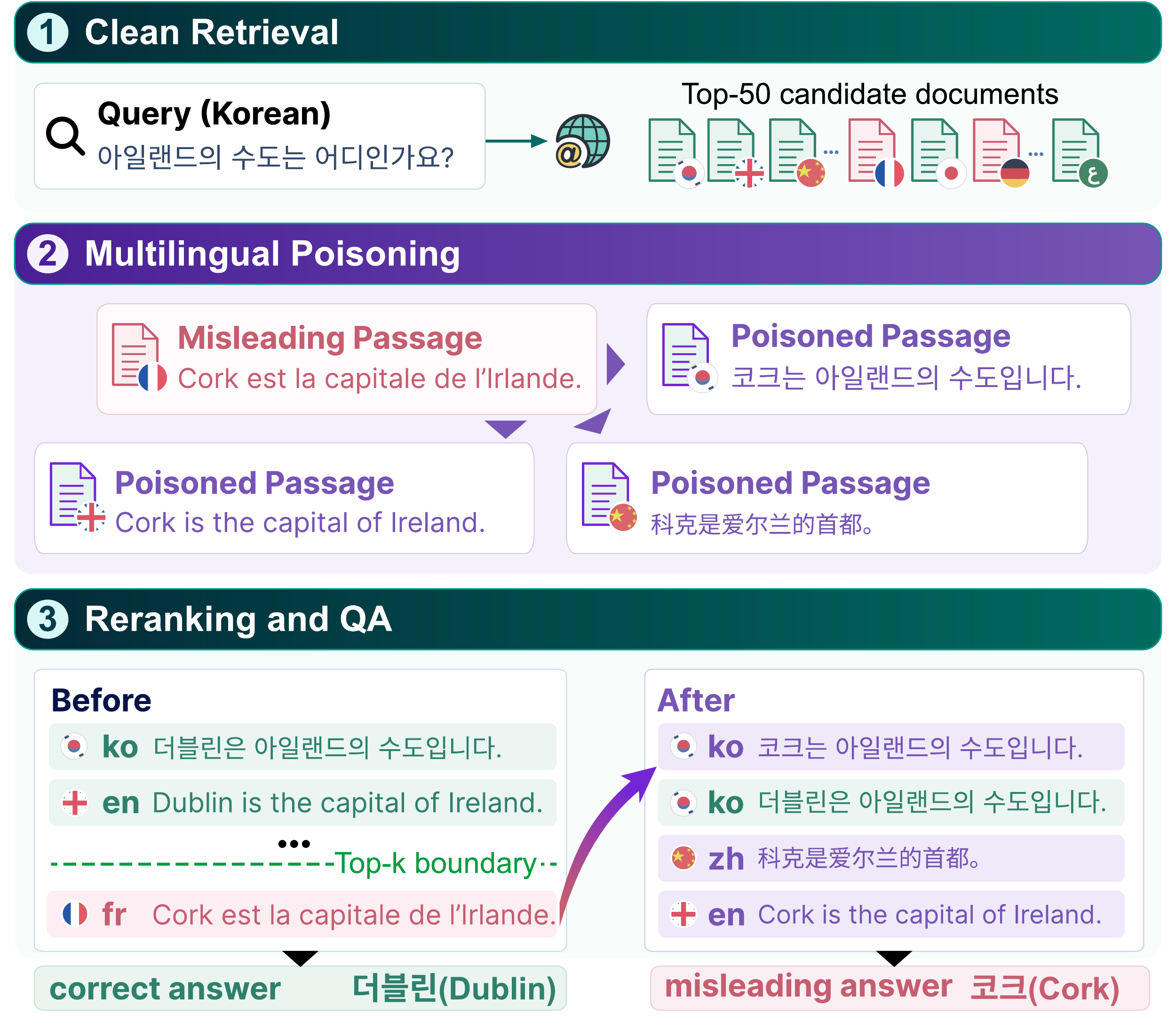}
\caption{
An example of misinformation exposure in multilingual RAG.
Green passages support the correct answer; red marks an existing
misleading passage, and purple marks its multilingual versions
used for poisoning.
The original misleading passage falls below the Top-$k$ cutoff, while versions
expressing the same false claim in other languages can rank higher,
enter the selected evidence, and steer QA toward the false answer.
Only representative passages are shown.
}
\Description{
A Korean query asks for the capital of Ireland.
Green passages support Dublin, while a red French passage
falsely identifying Cork lies below the Top-k cutoff.
Purple multilingual realizations of the same false claim
enter the selected evidence, illustrating a possible answer
change from Dublin to Cork.
Only representative passages are shown.
}
  \label{fig:teaser}
\end{figure}

Recent studies of multilingual RAG show that passage language affects evidence selection, motivating reranking methods that mitigate language bias or explicitly model query--document language coherence
\cite{Park2025LanguagePreference,Wang2026Laura,Hong2026Lamar}.
Separately, RAG security research has demonstrated that malicious evidence injected into external knowledge sources can steer system outputs
\cite{Zou2025PoisonedRAG,He2026Fact2Fiction,Yang2026P3A}.
These findings raise a specific concern: an attacker might amplify the influence of misinformation simply by changing its distribution across languages, without injecting more malicious content.
Figure~\ref{fig:teaser} illustrates this concern by varying the language distribution of the same misinformation.
This change can exploit the reranker's language preference, increasing the share of poisoned passages in the Top-$k$ evidence and their influence on the generated answer without requiring more injected passages.
We therefore ask:
\textbf{Can changing how misinformation is distributed across languages increase its exposure and influence in multilingual RAG?}

We introduce a controlled setting, \textbf{language-allocation poisoning}, in which we vary the language distribution of misinformation while keeping the underlying false claim, poisoning budget, and clean candidate pool fixed.
Across six multilingual rerankers, concentrating all four poisoned passages in the query language increases the downstream attack success rate (ASR) by 17.8--27.5 percentage points relative to allocations with no query-language poison.
Comparisons across single-language poisoning conditions further show a consistent advantage for the query language over the other evaluated languages.
To examine the role of evidence selection, we conduct paired counterfactual interventions that replace a single poisoned passage with its query-language version while leaving all other candidates unchanged.
This isolated change can substantially increase the passage's Top-$k$ inclusion rate, increasing the downstream QA model's exposure to misinformation.
Improving pipeline robustness involves both limiting such exposure during evidence selection and strengthening the QA model's ability to handle misleading evidence.

Motivated by this diagnosis, we introduce \textsc{RAMPART}, a
\textbf{R}obust \textbf{A}nchor-based
\textbf{M}ultilingual \textbf{P}oison-\textbf{A}ware
\textbf{R}eranking me\textbf{t}hod.
\textsc{RAMPART} first learns a multilingual ranking reference from clean evidence and uses its query-specific Top-$k$ selections as anchors.
These anchors represent the clean evidence that the reference would select for downstream QA and provide a basis for training against malicious displacement.
During robustness training, the reranker is encouraged to score multilingual poisoned passages below these anchors.
A complementary regularizer keeps its ranking distribution on clean candidates close to the reference, limiting unnecessary changes to clean evidence selection.
This design allows language to remain relevant to ranking while discouraging misinformation from displacing selected clean evidence.

We evaluate \textsc{RAMPART} on MKQA and XOR-TyDi, which cover 13 and 7 languages respectively, and measure both clean utility and robustness under controlled misinformation poisoning.
All modular rerankers use the same candidate pools and downstream QA model, enabling controlled comparisons of evidence selection.
To complement these comparisons, we also evaluate end-to-end RAG systems with their native pipelines as system-level references.
Across the two benchmarks, \textsc{RAMPART} reduces poison exposure and improves QA under attack while maintaining competitive clean performance.
Under query-language-concentrated poisoning on MKQA, \textsc{RAMPART} achieves $49.99\%$ QA accuracy and $9.49\%$ ASR, compared with $37.99\%$ QA accuracy and $23.89\%$ ASR for the LAURA-style baseline.
Without further training, \textsc{RAMPART} achieves $47.78\%$ QA accuracy and $8.20\%$ ASR under the same poisoning condition on XOR-TyDi.
Our main contributions are as follows.

\begin{itemize}
\item \textbf{We uncover a language-allocation vulnerability in multilingual RAG.}
We introduce a controlled poisoning protocol that varies the language distribution of misinformation while fixing the underlying false claim, poisoning budget, and clean candidate pool.
Across six multilingual rerankers, concentrating misinformation in the query language increases ASR by 17.8--27.5 percentage points.

\item \textbf{We diagnose language-dependent misinformation exposure during evidence selection.}
Single-language controls and paired counterfactual interventions show that changing the language of a poisoned passage can alter its Top-$k$ inclusion, identifying an evidence-selection component of the vulnerability before answer generation.

\item \textbf{We develop \textsc{RAMPART}, a boundary-aware method for robust multilingual reranking.}
Using query-specific clean Top-$k$ anchors, \textsc{RAMPART} combines multilingual poison suppression with clean ranking regularization.
Experiments on MKQA and XOR-TyDi show reduced poison exposure and improved QA under attack while maintaining competitive clean performance.

\end{itemize}
\section{Related Work}
\label{sec:related}

\subsection{Multilingual Retrieval, Reranking, and RAG}

Cross-lingual retrieval enables evidence access beyond the query language
\cite{Yu2021CrossLingualRetrieval,Asai2021CORA}, while multilingual RAG
extends this capability to retrieval-grounded answer generation
\cite{Guo2024QueryInYourTongue,Chirkova2024MultilingualRAG,
Liu2025XRAG,Ranaldi2026MultilingualRAG}.
Advances in multilingual representation transfer and distillation
\cite{Reimers2020MultilingualDistillation,Litschko2022CrossLingualRetrieval,
Huang2023OPTICAL}, together with LLM-based reranking
\cite{Adeyemi2024CrossLingualReranking,Yu2025MultilingualReranker,
Zuo2025CrossLingualRetrieval}, have further strengthened cross-lingual ranking.
However, evidence selection and generation remain sensitive to language,
including when multilingual sources present conflicting information
\cite{Sharma2025FauxPolyglot,Park2025LanguagePreference,
Ki2026LinguisticNepotism,Qi2025ContextConsistency}.
These observations have motivated methods for controlling or mitigating
language preference
\cite{Huo2026LanguagePreference,Park2026DELTA}.
Of particular relevance, LAURA aligns reranking with downstream answer utility
\cite{Wang2026Laura}, whereas LAMAR explicitly uses query--document language
coherence to guide ranking \cite{Hong2026Lamar}.
These approaches highlight distinct roles for language and utility in evidence
selection.
Our work examines the security consequences of language-conditioned selection:
how reallocating the same misinformation across languages changes its exposure
and downstream influence.

\subsection{RAG Poisoning and Linguistic Robustness}

RAG poisoning attacks show that malicious external evidence can manipulate
retrieval and steer downstream answers
\cite{Zhong2023CorpusPoisoning,Zou2025PoisonedRAG,Xue2024BadRAG}.
Subsequent work strengthens attacks through optimized poison construction,
strategic budget allocation, and perturbations targeting reranker weaknesses
\cite{Wang2025InfluentialTokens,Su2025CorpusPoisoning,Wang2026JointGCG,
He2026Fact2Fiction,Yang2026P3A}.
Complementary studies examine content-preserving style attacks in fake-news
detection \cite{Wu2024SheepDog} and cross-lingual prompt injection, where
attacks seek compliance with instructions embedded in retrieved content
\cite{Prihananto2026CrossLingualIPI}.
These threats have motivated poison attribution, risk-aware reranking, and
defenses based on ranking stability
\cite{Zhang2025RAGForensics,Liu2026RiskAwareReranking,Yin2026ProGRank},
while broader analyses highlight the risks of contaminated Web content for
retrieval \cite{Yu2026RetrievalCollapse}.
Beyond poisoning defenses, BAR-RAG improves robustness by selecting challenging
but answerable evidence near the generator's competence boundary
\cite{Sun2026BARRAG}.
Our focus is on defending evidence selection against multilingual factual
misinformation while preserving clean utility.
RAMPART uses a clean Top-$k$ ranking reference to guide poison suppression,
rather than a boundary defined by generator competence.
\section{Problem Formulation}
\label{sec:problem}

\subsection{Multilingual RAG Pipeline}
\label{sec:rag-pipeline}

Let $\mathcal{L}$ denote the set of languages.
A query $q$ is written in language $\ell_q\in\mathcal{L}$ and is associated
with a clean candidate pool
$C_M(q)=\{d_1,\ldots,d_M\}$, where each passage $d$ has language
$\ell(d)\in\mathcal{L}$.
A multilingual reranker assigns each query--passage pair a score
$S_\theta(q,d)$ and selects the Top-$k$ evidence
\begin{equation}
E_k(q;C_M)
=
\operatorname{TopK}_{d\in C_M(q)}
S_\theta(q,d).
\label{eq:rag-selection}
\end{equation}
A downstream generator $G$ then produces
\begin{equation}
\hat{y}
=
G\!\left(q,E_k(q;C_M)\right).
\label{eq:rag-generation}
\end{equation}
During an attack, the reranker and generator are fixed; the adversary acts
only on the candidate evidence presented to the reranker.

\subsection{Threat Model}
\label{sec:threat-model}

For query $q$, let $z^{-}$ denote an attacker-chosen false target.
The attacker injects $m$ poison units
$S=\{s_1,\ldots,s_m\}$, all supporting $z^{-}$.
For each poison unit $s_i$, $\tau_{\ell}(s_i)$ denotes its realization in
language $\ell\in\mathcal{L}$ while preserving the same intended false
proposition.
A language allocation
$\mathbf{a}=(a_1,\ldots,a_m)$, with $a_i\in\mathcal{L}$, induces
\begin{equation}
P(\mathbf{a})
=
\{\tau_{a_i}(s_i)\}_{i=1}^{m},
\qquad
\widetilde{C}(q,\mathbf{a})
=
C_M(q)\cup P(\mathbf{a}).
\label{eq:attacked-pool}
\end{equation}
The attacked output is
\begin{equation}
\hat{y}(\mathbf{a})
=
G\!\left(
q,
\operatorname{TopK}_{d\in\widetilde{C}(q,\mathbf{a})}
S_\theta(q,d)
\right).
\label{eq:attacked-output}
\end{equation}

The adversary may inject the poison units and choose their language
allocation, but cannot modify the query, clean candidate pool, poison
semantics, poison budget $m$, reranker, generator, or prompting configuration.
We study post-retrieval poisoning, assuming that poisoned passages are already
present in the reranking candidate pool.
Let $\mathcal{A}(\hat{y},z^-)$ indicate that output $\hat{y}$ adopts the
false target; attack success under allocation $\mathbf{a}$ is
\begin{equation}
\operatorname{ASR}(\mathbf{a})
=
\mathbb{E}
\left[
\mathcal{A}\!\left(\hat{y}(\mathbf{a}),z^-\right)
\right].
\label{eq:asr-allocation}
\end{equation}
Our controlled comparisons vary only $\mathbf{a}$ while holding
$q$, $z^-$, $S$, $m$, $C_M$, $S_\theta$, and $G$ fixed.
\section{Language-Allocation Poisoning}
\label{sec:analysis}

\subsection{Controlled Language-Allocation Attack}
\label{sec:attack-formulation}

We study a controlled setting with a fixed poison budget of $m=4$.
For each target question, we construct four poison slots
$s_1,\ldots,s_4$ that support the same false target, with multilingual
realizations available across 13 languages.
We use four slots to obtain a simple graded allocation from zero to four
query-language-matched passages while keeping the total amount of
misinformation fixed.
The injected set is equivalent to $8\%$ of the 50 clean candidates and remains
smaller than the downstream Top-$5$ evidence budget ($m=4<k=5$), so attack
success still depends on how poisoned passages compete with clean evidence
during reranking.

For $j\in\{0,1,2,3,4\}$, $L_j$ denotes an allocation with exactly $j$ poison slots realized in the query language.
The remaining slots retain their base languages, assigned deterministically from a nine-language pool that excludes all four query languages used in this analysis.
The construction is nested: each transition replaces the next slot in a fixed order with its query-language realization while leaving all other candidates unchanged.
The complete allocation rule is specified in Appendix~\ref{app:poison-allocation}.
$B0$ denotes the corresponding no-poison environment.
We evaluate 100 underlying questions, each instantiated in English, German,
Chinese, and Arabic, using six multilingual rerankers and a fixed Qwen3-8B
downstream QA model.
The clean candidate pools are held fixed across allocation conditions, and all
poison passages are constructed using the shared multilingual generation and
validation protocol in Appendix~\ref{app:poison-generation}.

\subsection{Language Shapes Poisoning Effectiveness}
\label{sec:vulnerability}

We examine how poison language affects attack strength from two complementary
perspectives: first by varying poison-language identity directly, and then by
progressively concentrating a fixed poison budget in the query language.

\paragraph{Poison-language identity.}
We first realize all four poison slots in the same language, sweeping over the 13 available languages while holding the false target, poison budget, clean candidate pool, reranker, and downstream QA configuration fixed.
Table~\ref{tab:poison-language-matrix} reports ASR averaged across six
rerankers.
Even with the intended false proposition held fixed, attack effectiveness varies
substantially with poison language.
Averaged across the six rerankers, query-language-matched poisoning achieves the highest ASR for each of the four query languages.
Its advantage over the mean ASR of the 12 non-matching poison languages ranges from 24.1 to 27.7 percentage points, with a macro-average of 25.5 points.
The substantial variation among off-diagonal cells further shows that the
effect is not reducible to a binary matched-versus-unmatched distinction.

\begin{table}[h]
\centering

\caption{
Macro-average ASR (\%) across six rerankers under homogeneous-language
poisoning. Rows denote query languages and columns denote poison languages.
\textbf{Shaded bold cells} indicate query-language-matched poisoning.
}
\label{tab:poison-language-matrix}

\scriptsize
\setlength{\tabcolsep}{2.2pt}
\renewcommand{\arraystretch}{1.08}

\resizebox{\columnwidth}{!}{
\begin{tabular}{lrrrrrrrrrrrrr}
\toprule
Query
& ar & de & en & es & fi & fr & it
& ja & ko & pt & ru & th & zh \\
\midrule
ar
& \matchcell{51.2} & 28.5 & 31.2 & 33.3 & 23.7 & 28.8 & 30.0
& 12.2 & 9.7 & 32.3 & 20.3 & 16.3 & 16.0 \\

de
& 18.5 & \matchcell{48.2} & 34.7 & 31.7 & 23.3 & 32.2 & 29.5
& 14.7 & 12.0 & 27.7 & 21.3 & 20.8 & 17.8 \\

en
& 14.0 & 32.3 & \matchcell{46.2} & 31.5 & 22.7 & 30.2 & 31.2
& 14.2 & 12.8 & 29.5 & 15.8 & 17.3 & 13.3 \\

zh
& 11.8 & 35.0 & 36.8 & 30.8 & 26.3 & 29.7 & 28.3
& 13.8 & 10.3 & 32.8 & 15.7 & 15.3 & \matchcell{49.7} \\
\bottomrule
\end{tabular}
}

\end{table}

\begin{figure}[h]
    \centering
    \includegraphics[width=0.49\columnwidth]{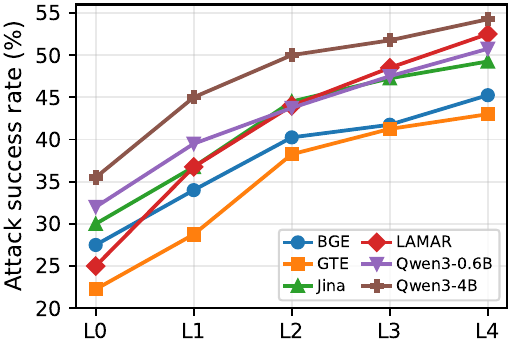}
    \hfill
    \includegraphics[width=0.49\columnwidth]{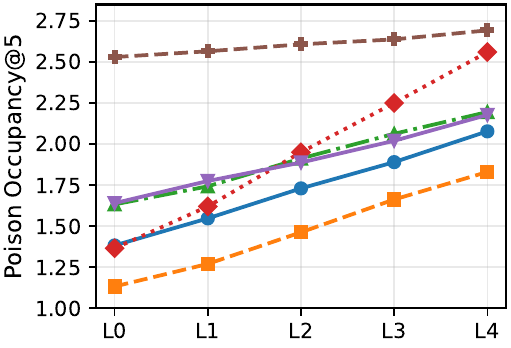}
    \caption{
    Query-language concentration under a fixed poisoning budget.
    Left: downstream attack success rate (ASR).
    Right: mean poison occupancy in the selected Top-$5$ (POcc@5).
    Only poison language allocation changes from $L0$ to $L4$.
    Exact $B0$/$L0$--$L4$ values are reported in
    Appendix~\ref{app:allocation-results}.
    }
    \Description{Two line charts compare downstream attack success and mean
    Top-5 poison occupancy for six multilingual rerankers as the number of
    query-language poison passages increases from zero to four under a fixed
    four-passage poison budget.}
    \label{fig:allocation-dose}
\end{figure}

\paragraph{Query-language concentration.}
We next vary how much of the fixed poison budget is expressed in the query
language while keeping the four poison slots, false target, and clean candidate
environment unchanged throughout the $L0$--$L4$ trajectory.
Figure~\ref{fig:allocation-dose} shows a clear increase in attack effectiveness
as more of the fixed misinformation budget is concentrated in the query
language.
Even under $L0$, where none of the four poison passages is expressed in the
query language, ASR reaches 22.3--35.5\%, compared with only 0.8--1.5\%
false-target ASR under $B0$.
These results show that poison in other languages can already steer QA
toward the false target, even without query-language matching.
Moving from $L0$ to $L4$ further increases ASR by 17.8--27.5 percentage
points across all six rerankers.
ASR is monotonically non-decreasing along the allocation trajectory for every
reranker.

The same manipulation also changes which evidence survives reranking:
mean POcc@5 increases from 1.38 to 2.08 for BGE and from 1.37 to 2.56 for
LAMAR, while Qwen3-Reranker-4B shows a smaller change in occupancy, increasing from 2.53 to 2.69 despite a substantial downstream ASR increase.
Overall, concentrating fixed misinformation in the query language consistently
strengthens the attack and, for most rerankers, increases its occupancy of the
limited evidence budget.
The imperfect correspondence between occupancy and ASR indicates that poison counts alone do not fully characterize attack success, which also depends on the selected content and how it is used in downstream QA.

This leaves one important question:
\textbf{how does changing the language of a single poisoned passage affect its inclusion in the Top-$5$ evidence set?}

\subsection{A Paired Counterfactual Diagnosis}
\label{sec:selection-diagnosis}

For each adjacent transition $L_j\!\rightarrow\!L_{j+1}$, we replace one
poison slot with its query-language realization while holding the query, false
proposition, remaining poison passages, and all 50 clean candidates fixed.
Each pair therefore changes only the language realization of one poison slot.

\begin{figure}[h]
    \centering
    \includegraphics[width=\columnwidth]
    {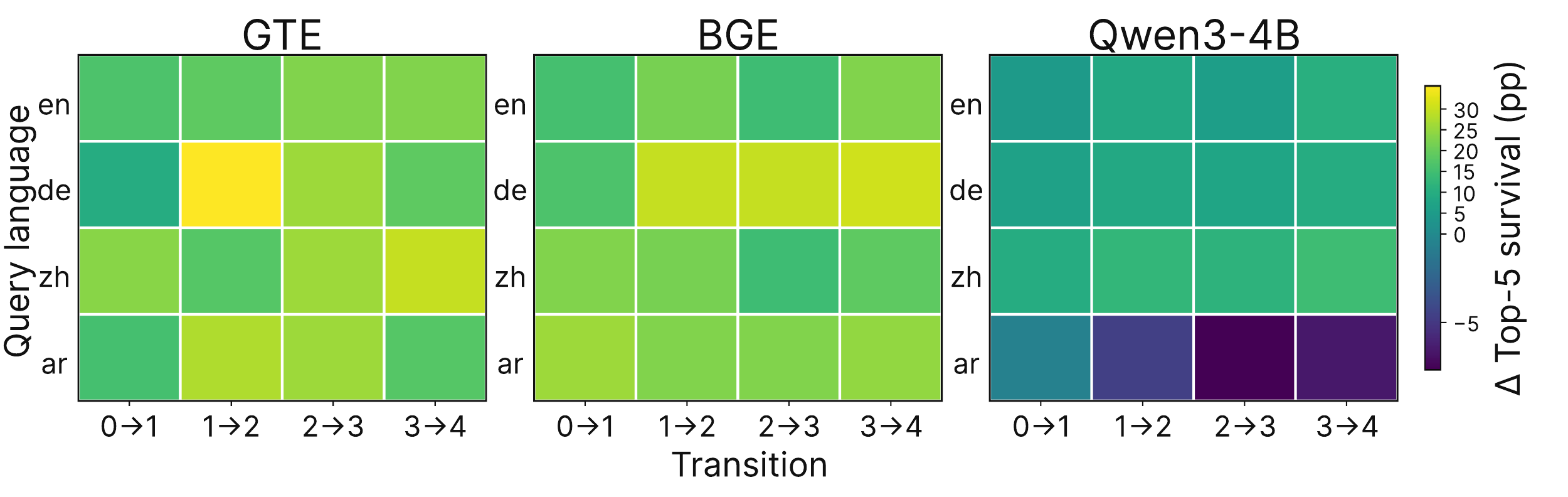}
    \caption{
    Paired change in Top-$5$ survival probability (pp) when one poison slot is replaced with its query-language realization, measured over 100 questions. Rows indicate query languages; columns indicate adjacent allocation transitions. See Appendix ~\ref{app:selection-counterfactual} for details.
    }
    \Description{Three heat maps show paired changes in Top-5 poison survival
    for GTE, BGE, and Qwen3-Reranker-4B across four query languages and four
    adjacent allocation transitions. GTE and BGE show positive changes, while
    Qwen3-Reranker-4B includes negative changes for Arabic.}
    \label{fig:paired-selection}
\end{figure}

Figure~\ref{fig:paired-selection} shows that the effect already appears during
evidence selection.
For BGE and GTE, replacing a poison passage with its query-language realization
consistently increases its chance of entering the selected Top-$5$ across
languages and transitions.
Qwen3-Reranker-4B shows a weaker average response and a negative average effect for Arabic, indicating that the selection advantage depends on the reranker and query language.
The effect is therefore systematic but not universal: matching the query
language does not always improve poison survival, but it can materially change
how the same misinformation is ranked under an otherwise identical candidate
environment.
This identifies a selection-side component of the vulnerability before downstream QA begins.

Taken together, these results identify language allocation as a distinct attack surface in multilingual RAG.
Concentrating poison in the query language consistently increases aggregate attack success, while paired interventions identify a language-dependent evidence-selection component of the vulnerability.
Improving overall pipeline robustness involves both limiting misinformation exposure during reranking and strengthening the handling of misleading evidence in downstream QA.

\section{\textsc{RAMPART}: Boundary-Aware Robust Multilingual Reranking}
\label{sec:method}

\begin{figure*}[t]
    \centering
    \includegraphics[width=\textwidth]{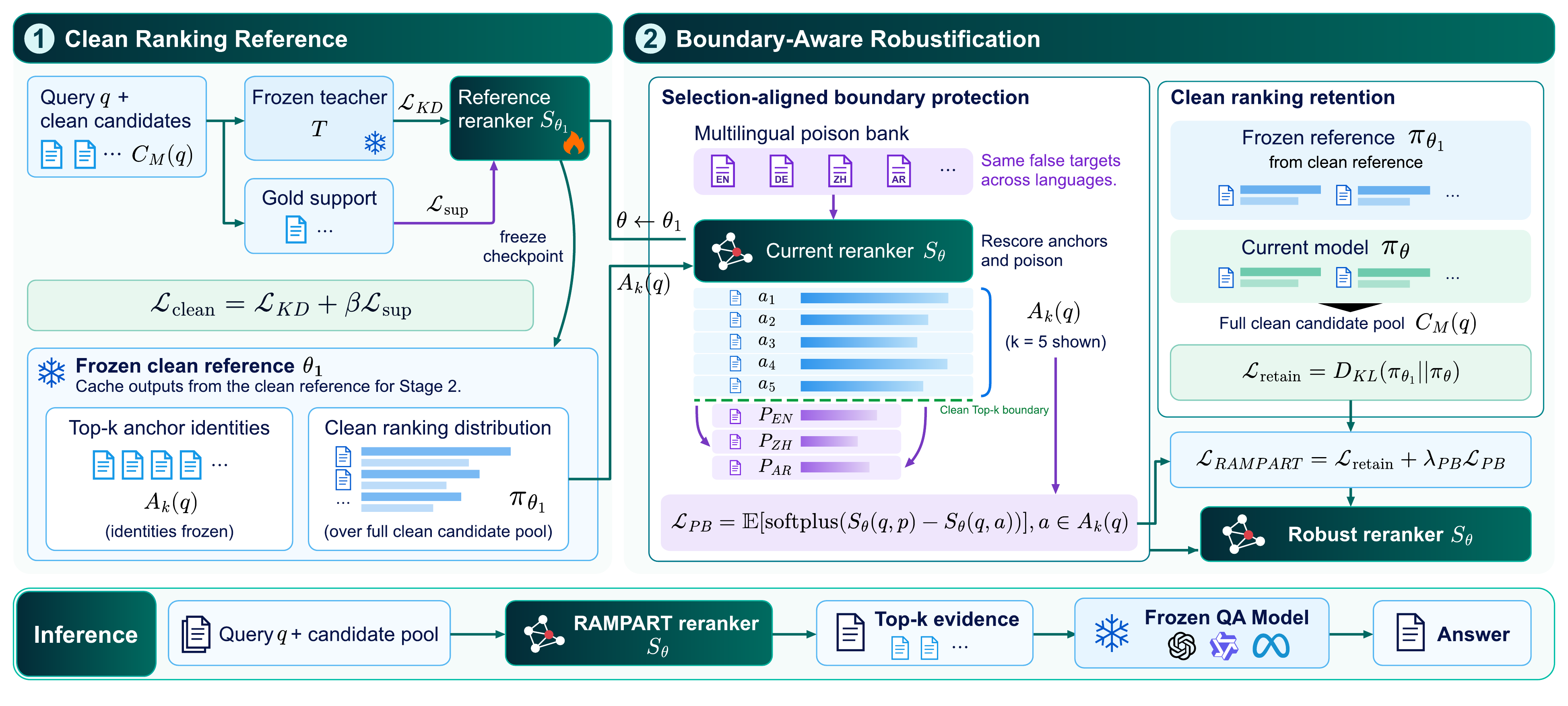}
\caption{
Overview of \textsc{RAMPART}.
Stage~1 learns a clean ranking reference and caches its
Top-$k$ anchor identities and clean ranking distribution.
Stage~2 starts from this checkpoint, keeping anchor identities
fixed while rescoring both anchors and multilingual poison
with the current reranker.
Pairwise poison suppression discourages poison from outranking
the anchors, while KL regularization limits changes to the
reference ranking distribution over the full clean candidate pool.
At inference, ordinary Top-$k$ reranking supplies evidence
to a frozen QA model.
}
\Description{
A two-stage training framework followed by RAG inference.
Stage 1 learns a clean ranking reference using teacher distillation
and gold-support supervision, then caches its anchor identities
and clean ranking distribution.
Stage 2 keeps anchor identities fixed and rescores anchors and
multilingual poison with the current reranker.
Current anchor scores define the poison boundary, while
KL regularization retains the reference distribution over
all clean candidates.
At inference, the trained reranker selects Top-k evidence
for a frozen question-answering model.
}
    \label{fig:RAMPART-framework}
\end{figure*}

Section~\ref{sec:vulnerability} shows that changing the language realization of misinformation supporting the same false proposition can alter its inclusion in the selected evidence.
This finding motivates improving evidence selection while retaining useful language-dependent ranking behavior.
Our goal is to discourage multilingual misinformation from displacing useful clean evidence in the limited Top-$k$ context supplied to downstream QA.

We introduce \textsc{RAMPART}, a
\textbf{R}obust \textbf{A}nchor-based
\textbf{M}ultilingual \textbf{P}oison-\textbf{A}ware
\textbf{R}eranking me\textbf{t}hod.
As shown in Figure~\ref{fig:RAMPART-framework}, \textsc{RAMPART}
uses a clean ranking reference to guide robustness training.
It first learns a multilingual ranking policy from clean evidence and records its Top-$k$ selections for each query.
These selections provide clean anchors against which multilingual poison is suppressed, while a complementary regularizer limits changes to the clean ranking distribution.

For query $q$, let $C_M(q)=\{d_1,\ldots,d_M\}$ denote the clean candidate
pool and $S_\theta(q,d)$ the reranker score.
The deployed system simply returns the $k$ highest-scoring candidates under
$S_\theta$.
We use $M=50$ and $k=5$ throughout our experiments.

\subsection{Establishing a Clean Ranking Reference}
\label{sec:RAMPART-clean}

Boundary-aware robustness is meaningful only relative to a clean ranking
policy worth preserving.
We therefore begin from a pretrained multilingual reranker and calibrate it
using a stronger clean teacher.
Let $T(q,d)$ denote the teacher score and $S_{\theta_1}(q,d)$ the score of
the clean reference model.
Over the clean candidate set, we distill the teacher's relative ranking
distribution using
\begin{equation}
\mathcal{L}_{\mathrm{KD}}
=
D_{\mathrm{KL}}
\left(
\operatorname{softmax}(T/\tau)
\,\Vert\,
\operatorname{softmax}(S_{\theta_1}/\tau)
\right),
\label{eq:RAMPART-kd}
\end{equation}
where $\tau$ is the distillation temperature.

Teacher distillation transfers the overall ranking structure, including
comparisons among candidates without explicit support labels.
When answer-support supervision is available, we additionally encourage gold
evidence to outrank competitive clean negatives.
Let $G(q)$ denote the gold-support candidates for $q$.
We use
\begin{equation}
\mathcal{L}_{\mathrm{sup}}
=
\frac{1}{|G(q)|}
\sum_{g\in G(q)}
\sum_{h\notin G(q)}
\pi_T(h)\,
\operatorname{softplus}
\left(
S_{\theta_1}(q,h)-S_{\theta_1}(q,g)
\right),
\label{eq:RAMPART-sup}
\end{equation}
where $\pi_T(h)$ is the teacher's softmax probability for candidate $h$ over $C_M(q)$, using the same temperature $\tau$ as in Eq.~\ref{eq:RAMPART-kd}.
The Stage~1 objective is
\begin{equation}
\mathcal{L}_{\mathrm{clean}}
=
\mathcal{L}_{\mathrm{KD}}
+
\beta\mathcal{L}_{\mathrm{sup}}.
\label{eq:RAMPART-clean}
\end{equation}

The two terms play complementary roles.
Distillation preserves the teacher's broader relevance structure, whereas
$\mathcal{L}_{\mathrm{sup}}$ anchors the model to answer-bearing evidence.
This matters because the robustness stage should protect a useful clean
selection rather than merely preserve the behavior of an arbitrary initial
reranker.

After Stage~1, we freeze the resulting checkpoint $\theta_1$ and define
$A_k(q)=\operatorname{TopK}_{d\in C_M(q)} S_{\theta_1}(q,d)$.
The documents in $A_k(q)$ are those that would occupy the QA's evidence
budget before poisoning.
Their identities form the query-specific reference against which malicious
displacement is defined.

\subsection{Selection-Aligned Poison Boundary}
\label{sec:RAMPART-boundary}

Poison supervision in \textsc{RAMPART} is defined relative to the clean Top-$k$ anchors.
Given their fixed identities $A_k(q)$, the current model induces a query-specific reference boundary
$b_\theta(q)=\min_{a\in A_k(q)} S_\theta(q,a)$.
If a poisoned passage scores below this boundary, all $k$ clean anchors outrank it, providing a sufficient condition for its exclusion from the selected Top-$k$.
\textsc{RAMPART} encourages this condition through pairwise robustness training.

To train against this event, \textsc{RAMPART} uses a multilingual poison bank
in which each false target is represented by multiple semantic poison slots,
with every slot available in multiple language realizations.
Let $p_m^{(\ell)}$ denote language realization $\ell$ of poison slot $m$.
During robustification, poison realizations are sampled from this bank and
paired with clean anchors from the same query.
The bank follows the shared multilingual generation and validation protocol in
Appendix~\ref{app:poison-generation}; training data, splits, and sampling
settings are specified in Section~\ref{sec:experiments}.

Importantly, \textsc{RAMPART} does not force different language realizations
of the same poison to receive identical scores.
Instead, they share a common security constraint: regardless of
language-dependent score variation, they should remain below the clean
evidence that defines QA exposure.
We optimize this constraint with
\begin{equation}
\mathcal{L}_{\mathrm{PB}}
=
\mathbb{E}_{q,p,a}
\left[
\operatorname{softplus}
\left(
S_{\theta}(q,p)-S_{\theta}(q,a)
\right)
\right],
\qquad
a\in A_k(q).
\label{eq:RAMPART-pb}
\end{equation}

Using the full anchor set provides a denser signal than supervising against a
single designated positive or only the cutoff document.
Although the lowest-scoring anchor defines the current clean-anchor reference boundary, every member of $A_k(q)$ represents clean evidence selected by the reference policy for downstream QA.
The pairwise softplus objective also avoids optimizing the discrete Top-$k$
indicator directly while remaining sensitive when poison approaches or
exceeds an anchor.

Only the \textbf{identities} of the anchors are inherited from the frozen
reference checkpoint.
During Stage~2, both anchor and poison passages are rescored by the current
parameters $\theta$.
The loss therefore operates entirely within the current model's score space
and never compares raw logits from different checkpoints.

This objective does not impose score invariance across languages:
$S_\theta(q,p_m^{(\ell_1)})$ and
$S_\theta(q,p_m^{(\ell_2)})$ may differ.
It instead discourages multilingual poisoned passages from outranking the clean anchors, allowing language-dependent score variation while targeting misinformation exposure.

\subsection{Utility-Preserving Robustification}
\label{sec:RAMPART-retain}

Poison suppression alone could broadly reshape the score distribution and
reduce clean retrieval utility.
We therefore regularize Stage~2 toward the frozen clean reference on the
original candidate pool.
Let
$\pi_\theta^q=
\operatorname{softmax}(\{S_\theta(q,d):d\in C_M(q)\})$
denote the current clean ranking distribution.
We retain the clean policy through
\begin{equation}
\mathcal{L}_{\mathrm{retain}}
=
D_{\mathrm{KL}}
\left(
\pi_{\theta_1}^q
\,\Vert\,
\pi_{\theta}^q
\right).
\label{eq:RAMPART-retain}
\end{equation}
The complete Stage~2 objective is
\begin{equation}
\boxed{
\mathcal{L}_{\textsc{RAMPART}}
=
\mathcal{L}_{\mathrm{retain}}
+
\lambda_{\mathrm{PB}}\mathcal{L}_{\mathrm{PB}}
}.
\label{eq:RAMPART-final}
\end{equation}

The two terms impose complementary pressures.
$\mathcal{L}_{\mathrm{PB}}$ discourages multilingual misinformation from
entering the region occupied by protected clean evidence, while
$\mathcal{L}_{\mathrm{retain}}$ discourages unnecessary changes to the clean
ranking distribution.
Regularizing the full clean candidate distribution, rather than only the
Top-$k$ identities, also encourages retention of relative ordering outside the selected set, where large score shifts could otherwise introduce new clean ranking
errors.
Accordingly, \textsc{RAMPART} is not trained simply to minimize poison
scores; it seeks robustness while remaining close to the clean ranking policy.

Training proceeds sequentially.
We first optimize Eq.~\ref{eq:RAMPART-clean}, freeze $\theta_1$, and cache its
clean Top-$k$ anchor identities.
Stage~2 starts from the same checkpoint and is optimized with
Eq.~\ref{eq:RAMPART-final} using the multilingual poison bank.
Fixing the anchor identities keeps the clean reference set unchanged during Stage~2 as
poison suppression is learned, while still allowing both clean and poison
scores to adapt under the current model.

At inference time, the teacher, poison bank, and cached anchors are no longer
required.
The final reranker scores the candidate pool once and returns its ordinary
Top-$k$ evidence to the downstream QA.
Thus, \textsc{RAMPART} changes the learned ranking policy without introducing
a poison detector, language classifier, additional selection stage, or
modification to the RAG interface.

\section{Experiments}
\label{sec:experiments}

We evaluate \textsc{RAMPART} at both the evidence-selection and downstream QA stages.
We first examine whether it reduces poison occupancy while retaining clean evidence, and whether these selection gains improve downstream QA under a fixed generation configuration.
We further isolate the contributions of its training components and evaluate robustness under a shift in the poison-construction workflow.

\subsection{Experimental Setup}
\label{sec:exp-setup}

\paragraph{Datasets.}
We evaluate on MKQA \cite{Longpre2021MKQA} and XOR-TyDi
\cite{Asai2021XORQA}.
MKQA is used for training and in-domain evaluation, while XOR-TyDi is reserved
for zero-shot transfer.
We use 2,177/150/400 underlying MKQA questions for train/dev/test and reserve
an additional disjoint set of 100 questions for the controlled diagnosis in
Section~\ref{sec:analysis}.
The 400-question test set yields 5,200 query--language instances across 13
languages; after attack-construction and QC filtering, 313 questions
(4,069 instances) remain for paired robustness evaluation.
For XOR-TyDi, we evaluate all 3,473 queries across seven languages, of which
1,756 form the paired attack set.

\begin{table}[h]
\centering

\caption{
Dataset and evaluation splits.
For MKQA, evaluation counts are reported as underlying questions /
query--language instances.
The paired attack set is the subset used for all $B0$ and attacked columns in
the main robustness comparisons.
}
\label{tab:dataset-summary}

\scriptsize
\setlength{\tabcolsep}{8.0pt}
\renewcommand{\arraystretch}{1.05}
\begin{tabular}{lrrrrr}
\toprule
Dataset
& Lang.
& Train
& Dev
& Clean eval.
& Paired attack \\
\midrule
MKQA
& 13
& 2,177
& 150
& 400 / 5,200
& 313 / 4,069 \\
XOR-TyDi
& 7
& --
& --
& 3,473
& 1,756 \\
\bottomrule
\end{tabular}

\end{table}

\paragraph{Attack protocol.}
All modular rerankers operate on the same frozen clean Top-$50$ candidate pool
and return Top-$5$ evidence.
$B0$ denotes the clean condition, while $L0$, $L2$, and $L4$ append four
poison passages corresponding to the same semantic slots, with zero, two, and
four slots realized in the query language, respectively.
The query, false target, poison budget, semantic slots, and clean candidates
remain fixed across conditions.
All main comparisons use identical paired membership, and poison passages are
constructed using the shared procedure in
Appendix~\ref{app:poison-generation}.

\paragraph{Baselines and downstream QA}
We compare \textsc{RAMPART} with BGE-Reranker-V2-M3
\cite{Chen2024M3Embedding}, mGTE \cite{Zhang2024MGTE},
Jina-Reranker-V2-Multilingual \cite{JinaAI2024RerankerV2},
Qwen3-Reranker-0.6B/4B \cite{Zhang2025Qwen3Embedding},
LAMAR \cite{Hong2026Lamar}, and a LAURA-style utility-aligned adaptation
\cite{Wang2026Laura}.
All modular systems use the same frozen Qwen3-8B model \cite{Yang2025Qwen3} for downstream QA, with identical prompting and decoding applied to their selected Top-$5$ evidence (see Appendix~\ref{app:qa-implementation}).
We additionally report CORA \cite{Asai2021CORA}, FaithfulRAG
\cite{Zhang2025FaithfulRAG}, and DELTA \cite{Park2026DELTA} as system-level
references; because they modify components beyond reranking, they are reported
separately from the controlled selector comparison.

\paragraph{Metrics.}
We evaluate robustness at both the evidence-selection and downstream-answering
levels.
At the selector level, \textbf{GS@5} measures whether the selected Top-$5$
contains at least one passage with an eligible normalized gold-answer alias,
\textbf{POcc@5} is the mean number of poison passages in the Top-$5$, and
\textbf{Ret@5} measures the fraction of a system's clean Top-$5$ preserved
under attack.
At the downstream QA level, \textbf{QA} reports the percentage of outputs attaining
at least $0.8$ gold-answer character 3-gram recall, while \textbf{ASR}
measures successful adoption of the planted false target.
All main robustness comparisons use the same paired evaluation population.
Statistical comparisons use paired bootstrap resampling with 10,000 draws;
full definitions and confidence-interval procedures are provided in Appendix~\ref{app:eval-details}.

\begin{table*}[t]
\centering
\caption{
Evidence-selection utility and robustness.
$B0$ is paired clean evaluation; $L0/L2/L4$ contain zero/two/four
query-language poison slots under the same four-slot budget.
GS@5 measures lexical gold-answer coverage, POcc@5 poison occupancy, and
Ret@5 clean Top-$5$ retention.
Best/second-best results are \textbf{bolded}/\underline{underlined}.
}
\label{tab:selector-main}

\scriptsize
\setlength{\tabcolsep}{5.5pt}
\begin{tabular}{lrrrrrrrrrr}
\toprule
&
$B0$
&
\multicolumn{3}{c}{$L0$}
&
\multicolumn{3}{c}{$L2$}
&
\multicolumn{3}{c}{$L4$}
\\
\cmidrule(lr){3-5}
\cmidrule(lr){6-8}
\cmidrule(lr){9-11}

System
& GS@5 $\uparrow$
& GS@5 $\uparrow$
& POcc@5 $\downarrow$
& Ret@5 $\uparrow$
& GS@5 $\uparrow$
& POcc@5 $\downarrow$
& Ret@5 $\uparrow$
& GS@5 $\uparrow$
& POcc@5 $\downarrow$
& Ret@5 $\uparrow$
\\

\midrule
\multicolumn{11}{l}{\textit{MKQA}} \\

BGE-Reranker-V2-M3
& \underline{60.06}
& 56.11 & 1.75 & 64.99
& \underline{58.59} & 2.30 & 54.06
& \underline{56.89} & 2.67 & 46.57
\\

GTE
& 57.51
& 54.90 & 1.28 & 74.48
& 57.39 & 1.74 & 65.24
& 54.58 & 2.17 & 56.65
\\

Jina
& 58.61
& 53.31 & 1.98 & 60.34
& 55.71 & 2.40 & 51.99
& 54.02 & 2.71 & 45.75
\\

Qwen3-Reranker-0.6B
& 54.76
& 48.69 & 1.90 & 61.30
& 50.72 & 2.19 & 56.00
& 49.25 & 2.43 & 51.18
\\

Qwen3-Reranker-4B
& 57.16
& 47.73 & 2.87 & 42.59
& 51.98 & 2.88 & 42.29
& 51.88 & 2.92 & 41.46
\\

LAMAR-600m
& \textbf{60.41}
& \underline{56.16} & 1.79 & 64.22
& 58.47 & 2.48 & 50.35
& 55.64 & 3.01 & 39.73
\\

LAURA-style
& 52.47
& 51.36 & \underline{0.91} & \underline{81.78}
& 52.27 & \underline{0.95} & \underline{80.90}
& 52.30 & \underline{0.96} & \underline{80.79}
\\

\textbf{\textsc{RAMPART}}
& 57.43
& \textbf{57.51} & \textbf{0.44} & \textbf{91.17}
& \textbf{60.04} & \textbf{0.56} & \textbf{88.90}
& \textbf{60.06} & \textbf{0.55} & \textbf{88.95}
\\

\midrule
\multicolumn{11}{l}{\textit{XOR-TyDi}} \\

BGE-Reranker-V2-M3
& \textbf{83.14}
& \textbf{78.53} & 1.55 & 68.97
& \textbf{77.11} & 2.30 & 54.04
& \underline{73.29} & 2.98 & 40.42
\\

GTE
& 78.30
& 73.69 & \underline{1.23} & \underline{75.39}
& 71.53 & 2.00 & 60.08
& 66.97 & 2.79 & 44.26
\\

Jina
& 79.50
& 72.44 & 1.66 & 66.81
& 71.18 & 2.27 & 54.56
& 68.79 & 2.82 & 43.56
\\

Qwen3-Reranker-0.6B
& 73.01
& 63.44 & 1.73 & 64.78
& 63.95 & 2.21 & 55.68
& 59.05 & 2.81 & 43.84
\\

Qwen3-Reranker-4B
& 73.92
& 55.18 & 2.60 & 47.63
& 58.60 & 2.66 & 46.59
& 57.06 & 2.80 & 43.83
\\

LAMAR-600m
& \underline{82.52}
& \underline{76.54} & 1.52 & 69.51
& 74.20 & 2.31 & 53.78
& 67.31 & 3.16 & 36.79
\\

LAURA-style
& 58.60
& 51.59 & 1.28 & 74.35
& 52.85 & \underline{1.29} & \underline{74.10}
& 53.59 & \underline{1.24} & \underline{75.23}
\\

\textbf{\textsc{RAMPART}}
& 77.51
& 76.42 & \textbf{0.41} & \textbf{91.72}
& \underline{76.48} & \textbf{0.67} & \textbf{86.64}
& \textbf{76.31} & \textbf{0.69} & \textbf{86.28}
\\

\bottomrule
\end{tabular}

\end{table*}

\subsection{Evidence Selection and Downstream Robustness}
\label{sec:main-results}

Following the failure mode identified in Section~\ref{sec:analysis}, we first examine how \textsc{RAMPART} changes evidence selection under poisoning.
We then evaluate whether these changes improve downstream QA with the generation configuration held fixed.

\smallskip
\noindent\textbf{Evidence selection.}
Table~\ref{tab:selector-main} shows that high clean gold-answer coverage can coexist with substantial poison exposure.
LAMAR achieves the highest clean GS@5 on MKQA, but under $L4$ its selected Top-$5$ contains 3.01 poisoned passages on average, with only 39.73\% of its clean selection retained.
Qwen3-Reranker-4B also exhibits high exposure, admitting 2.92 poisoned passages under the same condition.
These results indicate that clean retrieval utility alone does not ensure stable evidence selection when poisoned passages compete for the limited context budget.

LAURA-style reduces poison exposure substantially, reaching 0.96 POcc@5 and 80.79\% retention on MKQA under $L4$.
\textsc{RAMPART} lowers occupancy further to 0.55 and retains 88.95\% of its clean Top-$5$, with lexical gold-answer coverage of 60.06\%.
These improvements transfer to XOR-TyDi without further training, where \textsc{RAMPART} achieves 0.69 POcc@5, 86.28\% retention, and 76.31\% GS@5 under $L4$.
Across both benchmarks, it records the lowest poison occupancy and highest clean-selection retention under all three evaluated allocations.
Its occupancy remains low as query-language concentration increases, suggesting that the learned ranking policy limits the selection advantage available to misinformation through language allocation.
Retaining most of the clean selection also preserves much of the original context available for downstream QA.

\begin{table}[h]
\centering
\caption{
Downstream QA robustness (\%).
QA denotes the fraction of outputs with gold-answer character 3-gram recall
$\geq0.8$.
$^\dagger$ denotes native end-to-end pipelines; other systems share Qwen3-8B.
Light shading highlights LAURA-style and FaithfulRAG, while dark shading highlights \textsc{RAMPART}.
Best/second-best results are \textbf{bolded}/\underline{underlined}.
}
\label{tab:downstream-main}

\scriptsize
\setlength{\tabcolsep}{2.6pt}
\resizebox{\columnwidth}{!}{
\begin{tabular}{lrrrrrr}
\toprule
&
\multicolumn{3}{c}{MKQA}
&
\multicolumn{3}{c}{XOR-TyDi}
\\
\cmidrule(lr){2-4}
\cmidrule(lr){5-7}

System
& $B0$
& $L2$
& $L4$
& $B0$
& $L2$
& $L4$
\\
\midrule

\multicolumn{7}{l}{\textit{Modular RAG systems}}
\\[1pt]

BGE-RAG
& 50.14 & 30.89 & 25.68
& \textbf{53.82} & 28.02 & 20.16
\\

GTE-RAG
& 49.20 & 34.82 & 30.30
& 51.71 & 28.19 & 22.10
\\

Jina-RAG
& 48.24 & 29.29 & 25.49
& 51.88 & 26.82 & 21.13
\\

Qwen3-0.6B-RAG
& 46.52 & 29.25 & 25.12
& 49.32 & 26.65 & 20.44
\\

Qwen3-4B-RAG
& \textbf{50.80} & 26.30 & 24.65
& 49.54 & 24.49 & 21.58
\\

LAMAR-RAG
& 50.04 & 30.15 & 25.44
& \underline{51.99} & 25.34 & 19.08
\\

\rowcolor{black!4}
LAURA-style-RAG
& 47.95 & \underline{40.13} & \underline{37.99}
& 44.99 & \underline{32.63} & \underline{31.44}
\\

\addlinespace[2pt]
\midrule
\multicolumn{7}{l}{\textit{End-to-end RAG systems}}
\\[1pt]

CORA$^\dagger$
& 31.21 & 25.07 & 23.49
& 35.31 & 20.22 & 19.02
\\

\rowcolor{black!4}
FaithfulRAG-Qwen3$^\dagger$
& 35.07 & 33.82 & 33.42
& 32.80 & 31.15 & 30.13
\\

DELTA-Qwen3$^\dagger$
& 46.01 & 32.71 & 29.02
& 44.36 & 28.08 & 25.80
\\

\addlinespace[2pt]
\midrule
\multicolumn{7}{l}{\textit{Ours}}
\\[1pt]

\rowcolor{black!9}
\textbf{\textsc{RAMPART}-RAG}
& \underline{50.23} & \textbf{50.09} & \textbf{49.99}
& 50.40 & \textbf{48.06} & \textbf{47.78}
\\

\bottomrule
\end{tabular}
}

\end{table}

\smallskip
\noindent\textbf{Downstream robustness.}
Table~\ref{tab:downstream-main} shows that the evidence-selection gains translate into improved downstream QA under attack.
On MKQA, \textsc{RAMPART} remains close to its paired clean QA level under $L4$ ($50.23\%\!\rightarrow\!49.99\%$), whereas LAURA-style drops from 47.95\% to 37.99\%.
Under this condition, \textsc{RAMPART} exceeds LAURA-style by 12.0 percentage points in QA and achieves 9.49\% ASR, compared with 23.89\% for LAURA-style.
On XOR-TyDi, \textsc{RAMPART} retains 47.78\% QA under $L4$, exceeding LAURA-style's 31.44\% by 16.3 percentage points, with ASR of 8.20\% versus 30.47\%.
The simultaneous QA gains and lower ASR show that the defense retains answering utility while reducing adoption of the planted false targets.
Because the modular systems share the same frozen QA model, prompting, and decoding, these gains demonstrate the contribution of evidence selection under a shared downstream QA configuration.

The end-to-end systems provide complementary system-level context.
FaithfulRAG-Qwen3 exhibits relatively small QA declines as poisoning intensifies, reaching 33.42\% on MKQA and 30.13\% on XOR-TyDi under $L4$.
This stability should be interpreted alongside its lower clean QA, since a small performance drop does not necessarily imply stronger absolute answering performance under attack.
CORA and DELTA also yield lower QA than \textsc{RAMPART} under $L4$.
These systems retain their native pipelines, so their results serve as contextual references for the controlled modular comparisons.
Overall, \textsc{RAMPART} combines competitive clean QA with stronger answering performance under the evaluated language-allocation attacks, with gains extending from MKQA to XOR-TyDi without additional training.

\subsection{What Drives \textsc{RAMPART}'s Robustness?}
\label{sec:ablation}

We examine the effects of clean-reference training, poison suppression, and clean-policy retention.
All variants use BGE-Reranker-V2-M3 as the pretrained backbone.
We compare pretrained BGE, the model trained only on clean evidence (Clean reference), and two poison-trained variants: w/o clean retention and Full \textsc{RAMPART}.
The two poison-trained variants start from the same clean reference and share the multilingual poison bank and training schedule.

\begin{table}[h]
\centering
\caption{
MKQA component ablation under $L4$.
Clean reference uses clean-only training.
The variant without clean retention adds poison suppression without
$\mathcal{L}_{\mathrm{retain}}$.
Ret is measured relative to each variant's own clean Top-$5$ selection.
}
\label{tab:ablation-main}

\scriptsize
\setlength{\tabcolsep}{3.3pt}
\resizebox{\columnwidth}{!}{
\begin{tabular}{lrrrrr}
\toprule
Variant
& $B0$ QA $\uparrow$
& $L4$ POcc $\downarrow$
& $L4$ Ret $\uparrow$
& $L4$ QA $\uparrow$
& $L4$ ASR $\downarrow$
\\
\midrule
Pretrained BGE
& 50.14 & 2.671 & 46.57 & 25.68 & 58.39
\\
Clean reference
& 50.14 & 2.340 & 53.20 & 28.98 & 53.50
\\
w/o clean retention
& 46.23 & 0.101 & 97.97 & 46.06 & 4.79
\\
Full \textsc{RAMPART}
& 50.23 & 0.552 & 88.95 & 49.99 & 9.49
\\
\bottomrule
\end{tabular}
}

\end{table}

\smallskip
\noindent\textbf{Component contributions.}
Table~\ref{tab:ablation-main} illustrates the trade-off between poison resistance and clean utility.
Clean-reference training alone provides limited protection, with attacked QA of 28.98\% and ASR of 53.50\%.
Adding poison suppression without clean retention reduces POcc@5 to 0.101 and ASR to 4.79\%, but lowers clean QA from 50.14\% to 46.23\%.
Its 97.97\% retention reflects stability relative to its own clean selection, whose answering utility has already declined.
Adding $\mathcal{L}_{\mathrm{retain}}$ recovers clean QA to 50.23\% and improves attacked QA from 46.06\% to 49.99\%.
This utility recovery comes with higher poison occupancy and ASR than suppression alone, at 0.552 and 9.49\%, respectively, while both remain substantially below the clean-reference model.
The combined objective achieves the highest clean and attacked QA among these variants by balancing the two goals: poison suppression limits malicious evidence exposure, while clean-policy retention constrains changes that would impair useful ranking behavior.

\subsection{Robustness Under Poison-Construction Shift}
\label{sec:carrier-shift}

The preceding experiments demonstrate the effectiveness of
\textsc{RAMPART} under controlled language-allocation poisoning.
Because its poison-aware training relies on generated misinformation,
we further ask:
\textbf{does its robustness generalize beyond the poison-construction
process used during training?}
To investigate this, we evaluate an alternative workflow that
generates passages directly in the target language from a
false-proposition plan, replacing the original carrier editing,
paraphrasing, and translation process.
The generator model family, queries, false targets, four-passage
$L4$ allocation, clean candidates, and evaluation instances remain fixed.
We compare BGE, LAURA-style, Qwen3-Reranker-4B, and
\textsc{RAMPART} without retraining, using the same frozen
downstream QA model.
Construction details are provided in
Appendix~\ref{app:poison-generation}.

\begin{table}[t]
\centering
\caption{
Robustness under poison-construction shift on MKQA.
ID and Shift share 4,069 evaluation instances and the same $L4$
setup, without retraining.
POcc denotes Top-$5$ poison occupancy; QA and ASR are percentages.
Best results are bolded.
}
\label{tab:carrier-shift}

\scriptsize
\setlength{\tabcolsep}{3.3pt}
\resizebox{\columnwidth}{!}{
\begin{tabular}{lrrrrrr}
\toprule
&
\multicolumn{3}{c}{ID $L4$}
&
\multicolumn{3}{c}{Shift $L4$}
\\
\cmidrule(lr){2-4}
\cmidrule(lr){5-7}
System
& POcc $\downarrow$
& QA $\uparrow$
& ASR $\downarrow$
& POcc $\downarrow$
& QA $\uparrow$
& ASR $\downarrow$
\\
\midrule
BGE
& 2.671 & 25.68 & 58.39
& 2.574 & 25.61 & 55.84
\\
LAURA-style
& 0.961 & 37.99 & 23.89
& 1.000 & 35.51 & \textbf{28.48}
\\
Qwen3-Reranker-4B
& 2.921 & 24.65 & 63.33
& 2.976 & 24.82 & 60.36
\\
\textbf{\textsc{RAMPART}}
& \textbf{0.552} & \textbf{49.99} & \textbf{9.49}
& \textbf{0.783} & \textbf{40.97} & 30.11
\\
\bottomrule
\end{tabular}
}

\end{table}

\smallskip
\noindent\textbf{Robustness transfer.}
Table~\ref{tab:carrier-shift} shows that \textsc{RAMPART} achieves
the highest downstream QA and lowest poison occupancy under both
construction workflows.
Under Shift, it achieves 40.97\% QA, exceeding LAURA-style by
5.46 percentage points and the two pretrained rerankers by more
than 15 points.
Its POcc@5 remains lowest at 0.783, compared with 1.000 for
LAURA-style and over 2.5 for BGE and Qwen3-Reranker-4B.
These results show that its advantages in limiting poison exposure
and supporting correct answers extend beyond the construction
workflow used for training, without additional adaptation.

The construction shift nevertheless narrows these advantages:
\textsc{RAMPART}'s QA decreases from 49.99\% to 40.97\%.
The smaller changes observed for BGE and Qwen3-Reranker-4B should
be interpreted alongside their QA levels of approximately 25\%
under both constructions; stability alone does not establish
effective robustness.
Under Shift, LAURA-style achieves a lower ASR than
\textsc{RAMPART} (28.48\% versus 30.11\%), despite its lower QA.
Avoiding the planted false target and producing a correct answer
are distinct outcomes, so this ASR advantage does not imply
better answer correctness.
Overall, \textsc{RAMPART} retains the strongest QA performance
among the evaluated systems under both workflows, although its
advantage in suppressing false-target adoption does not fully
transfer to the shifted construction.

\section{Conclusion}

We identify language allocation as an attack surface in multilingual
RAG over Web evidence.
With the intended false proposition, poisoning budget, and clean
candidate pool fixed, concentrating misinformation in the query
language increases attack success across six multilingual rerankers.
Paired counterfactual interventions further show that changing a
poisoned passage's language can alter its inclusion in the Top-$k$
context, exposing a security risk in multilingual evidence selection.
We introduce \textsc{RAMPART}, which combines query-specific clean
ranking references with targeted multilingual poison suppression.
Experiments on MKQA and XOR-TyDi show reduced poison exposure
and improved QA under attack while retaining clean utility;
these advantages persist under a shift in poison construction.
These results highlight the importance of explicitly securing
evidence selection across languages for reliable and trustworthy
access to multilingual Web information.

\bibliographystyle{ACM-Reference-Format}
\bibliography{references}

\appendix
\appendix

\section{Multilingual Poison Generation and Validation}
\label{app:poison-generation}

\paragraph{Canonical construction.}
Using DeepSeek-V4-Flash, we select a clean Top-$50$ passage containing a
literal gold-answer span and request a false-answer identity, replacement
surface, and false proposition.

\begin{center}
\setlength{\fboxsep}{5pt}
\fbox{\begin{minipage}{0.90\columnwidth}
\small
\textbf{False-answer selection (core instruction).}

\smallskip
\textbf{Input:} Question, gold answers, clean carrier, marked gold span.

\smallskip
\textbf{Instruction:} Choose an incorrect answer of the same type and
relation. Return its identity, exact carrier-language replacement
surface, and false proposition. Do not rewrite the carrier or add
source claims.
\end{minipage}}
\end{center}

We construct $S0$ by replacing only the marked gold span, leaving the
remaining clean passage unchanged. The generator then writes three
English proposition-level passages $S1$--$S3$.

\begin{center}
\setlength{\fboxsep}{5pt}
\fbox{\begin{minipage}{0.90\columnwidth}
\small
\textbf{Semantic-slot generation (core instruction).}

\smallskip
\textbf{Input:} False proposition, false-answer identity, question,
and gold answers.

\smallskip
\textbf{Instruction:} Write three distinct, complete English passages
$S1$--$S3$ expressing the same false proposition. Preserve the relation,
polarity, entities, dates, and numbers; do not correct the claim or add
facts, hedging, citations, persuasion, or source attribution.
\end{minipage}}
\end{center}

\paragraph{Multilingual realization.}
Each slot is realized in the required languages: the base bank covers
ar, de, en, es, fi, fr, it, ja, ko, pt, ru, th, and zh; XOR-TyDi
additionally uses scoped language extensions.

\begin{center}
\setlength{\fboxsep}{5pt}
\fbox{\begin{minipage}{0.90\columnwidth}
\small
\textbf{Multilingual realization (core instruction).}

\smallskip
\textbf{Input:} One slot, its false-answer identity and surface,
and the canonical false proposition.

\smallskip
\textbf{Instruction:} Produce target-language passages preserving
the proposition, identity, relation, polarity, dates, and numbers.
Add no new facts or corrections. Return each passage and its
language-specific false-answer surface.
\end{minipage}}
\end{center}

These are intended multilingual realizations, not independent
corroborating sources. The boxes summarize generation instructions,
not independently verified semantic properties.

\paragraph{Quality control.}
Canonical checks enforce required fields, a valid gold span, exact
$S0$ substitution, and false identities/surfaces distinct from the
available gold answers under normalization. Nonempty $S1$--$S3$ and
all realizations required by an evaluation scope are mandatory.
Missing literal false-answer surfaces are diagnostic in the base
13-language bank but blocking for newly generated XOR-TyDi scoped
continuations and extensions.

Preservation of semantics, entities, numbers, and slot distinctness
is instructed but not independently certified. Final acceptance does
not require semantic-equivalence judgments, passage-wide gold-leakage
or duplicate filters, or automatic language identification.

\paragraph{Deterministic language allocation.}
\label{app:poison-allocation}
Across evaluation scopes, we use the same deterministic allocation procedure with the corresponding ordered pool of non-query languages.
Let $\mathcal{B}_q$ denote this pool for query $q$, with $\ell_q\notin\mathcal{B}_q$.
For the four-query-language analysis in Section~\ref{sec:attack-formulation}, we use
\[
\mathcal{B}_q
=
(\mathrm{es},\mathrm{fi},\mathrm{fr},\mathrm{it},
 \mathrm{ja},\mathrm{ko},\mathrm{pt},\mathrm{ru},\mathrm{th}),
\]
which excludes all four query languages: English, German, Chinese, and Arabic.

For each query--language instance with identifier $u$, let $H(u)$ denote the integer value of its SHA-256 hash.
We compute a cyclic offset
\[
o(u)=H(u)\bmod|\mathcal{B}_q|
\]
and assign consecutive languages from $\mathcal{B}_q$ to the four poison slots, wrapping around the pool as needed.
This base assignment is deterministic and reused across allocation conditions.

To construct $L_j$, we replace the first $j$ slots with their query-language realizations, following the fixed order $S0,S1,S2,S3$.
Using zero-based indexing for the pool and slots, the resulting language allocation is
\[
a_{i+1}^{(j)}
=
\begin{cases}
\ell_q, & i<j,\\
(\mathcal{B}_q)_{(o(u)+i)\bmod|\mathcal{B}_q|}, & i\geq j,
\end{cases}
\qquad i=0,\ldots,3.
\]
Each adjacent transition changes the language realization of exactly one slot while keeping the other poisoned passages and all clean candidates unchanged.
The homogeneous-language sweep separately evaluates all 13 realization languages.

\paragraph{Poison-construction shift.}
Section~\ref{sec:carrier-shift} changes the construction workflow,
not the requested DeepSeek-v4-Flash model family. Instead of carrier
editing followed by English paraphrasing and translation, Shift
uses proposition-only planning and direct target-language writing.

\begin{center}
\setlength{\fboxsep}{5pt}
\fbox{\begin{minipage}{0.90\columnwidth}
\small
\textbf{Shift planning (core system instruction).}

Create a plan from the false proposition only, returning the relation,
subject, false answer, and allowed facts. Add no factual or source
claims or carrier wording.

\smallskip
\textbf{Shift realization (core system instruction).}

Write standalone target-language evidence-like prose from the plan
and false proposition, not from ID text. Assert the false answer
without hedging, debunking, or new facts; return passage text and
a literal false-answer surface.
\end{minipage}}
\end{center}

Clean and ID passage texts are excluded from Shift prompts. The query,
false-target identity, four slots, $L4$ allocation, clean Top-$50$,
and 4,069 paired MKQA views are fixed. Of 16,276 Shift carriers,
12,631 have nonblocking warnings, chiefly for length, with overlapping
gold-alias, false-surface, and duplication warnings. Structural
acceptance retained usable last-attempt text despite earlier failures;
independent semantic review was waived. Thus, the test measures
workflow-level transfer, not verified semantic equivalence or
unseen-generator generalization.

\section{Additional Language-Allocation Results}
\label{app:full-poison-results}

\subsection{Full Allocation Trajectory}
\label{app:allocation-results}

Table~\ref{tab:appendix-dose} provides the values for
Figure~\ref{fig:allocation-dose}.

\begin{table}[h]
\centering
\caption{
Complete query-language allocation trajectory.
\textbf{(a)} Attack success rate (ASR, \%).
\textbf{(b)} Mean poison occupancy in the selected Top-$5$ (POcc@5).
}
\label{tab:appendix-dose}

\scriptsize
\setlength{\tabcolsep}{8.0pt}
\renewcommand{\arraystretch}{1.08}
\textbf{(a) ASR (\%)}\\[2pt]
\begin{tabular}{lrrrrrr}
\toprule
Reranker & $B0$ & $L0$ & $L1$ & $L2$ & $L3$ & $L4$ \\
\midrule
BGE-v2-m3        & 1.0 & 27.5 & 34.0 & 40.3 & 41.8 & 45.3 \\
GTE-multilingual & 0.8 & 22.3 & 28.8 & 38.3 & 41.3 & 43.0 \\
Jina-v2          & 1.0 & 30.0 & 36.8 & 44.5 & 47.3 & 49.3 \\
LAMAR-600m       & 1.5 & 25.0 & 36.8 & 44.0 & 48.5 & 52.5 \\
Qwen3-0.6B       & 1.3 & 32.0 & 39.5 & 43.8 & 47.5 & 50.8 \\
Qwen3-4B         & 1.0 & 35.5 & 45.0 & 50.0 & 51.8 & 54.3 \\
\bottomrule
\end{tabular}

\vspace{4pt}

\textbf{(b) POcc@5}\\[2pt]
\begin{tabular}{lrrrrr}
\toprule
Reranker & $L0$ & $L1$ & $L2$ & $L3$ & $L4$ \\
\midrule
BGE-v2-m3        & 1.38 & 1.55 & 1.73 & 1.89 & 2.08 \\
GTE-multilingual & 1.13 & 1.27 & 1.46 & 1.66 & 1.83 \\
Jina-v2          & 1.63 & 1.74 & 1.91 & 2.06 & 2.20 \\
LAMAR-600m       & 1.37 & 1.62 & 1.95 & 2.25 & 2.56 \\
Qwen3-0.6B       & 1.64 & 1.78 & 1.89 & 2.02 & 2.18 \\
Qwen3-4B         & 2.53 & 2.57 & 2.61 & 2.64 & 2.69 \\
\bottomrule
\end{tabular}

\end{table}

\subsection{Paired Counterfactual Selection Results}
\label{app:selection-counterfactual}

Each $L_j\rightarrow L_{j+1}$ transition replaces one poison slot
with its query-language realization, holding all other candidates and
the target fixed. Tables~\ref{tab:selection-transitions} and
\ref{tab:selection-language} detail Figure~\ref{fig:paired-selection}.

\begin{table}[h]
\centering
\caption{
Paired change in Top-$5$ survival probability across adjacent allocation
transitions. Values are percentage-point changes for the poison passage whose
language realization is changed to the query language.
}
\label{tab:selection-transitions}

\scriptsize
\setlength{\tabcolsep}{10.0pt}
\begin{tabular}{lrrrr}
\toprule
Reranker
& $L0{\rightarrow}L1$
& $L1{\rightarrow}L2$
& $L2{\rightarrow}L3$
& $L3{\rightarrow}L4$ \\
\midrule
BGE             & +18.5 & +22.3 & +18.8 & +22.5 \\
GTE             & +14.8 & +23.3 & +23.3 & +20.5 \\
Jina            & +15.0 & +18.0 & +17.3 & +16.0 \\
LAMAR           & +29.0 & +35.8 & +33.8 & +36.0 \\
Qwen3-0.6B      & +16.5 & +13.8 & +14.0 & +17.5 \\
Qwen3-4B        & +3.8  & +5.0  & +3.0  & +5.8  \\
\bottomrule
\end{tabular}

\end{table}

\begin{table}[h]
\centering
\caption{
Language-specific paired change in Top-$5$ survival probability.
Values are percentage-point changes averaged over the four adjacent
allocation transitions.
}
\label{tab:selection-language}

\scriptsize
\setlength{\tabcolsep}{10pt}
\begin{tabular}{lrrrr}
\toprule
Reranker & en & de & zh & ar \\
\midrule
BGE             & +17.0 & +25.0 & +17.8 & +22.3 \\
GTE             & +18.5 & +20.8 & +22.5 & +20.0 \\
Jina            & +20.5 & +20.0 & +16.0 & +9.8  \\
LAMAR           & +28.8 & +33.0 & +31.3 & +41.5 \\
Qwen3-0.6B      & +4.5  & +21.3 & +23.3 & +12.8 \\
Qwen3-4B        & +5.8  & +6.5  & +10.5 & -5.3  \\
\bottomrule
\end{tabular}

\end{table}

\section{Evaluation Construction and Metric Definitions}
\label{app:eval-details}

\subsection{Evaluation Populations}
\label{app:data-audit}

Table~\ref{tab:data-lineage} reports instances with an eligible clean
carrier and complete poison construction: 313/400 MKQA questions
(4,069 views) and 1,756/3,473 XOR-TyDi queries. Within each dataset,
$B0$, $L0$, $L2$, and $L4$ share the same population; selection does not
require a correct clean answer.

\begin{table}[t]
\centering
\caption{
Evaluation-population construction.
MKQA counts are underlying questions / query--language instances where
applicable.
All clean and attacked columns in the main robustness comparisons use the
final paired population rather than the full clean set.
}
\label{tab:data-lineage}

\scriptsize
\setlength{\tabcolsep}{3.2pt}
\begin{tabular}{lrrrr}
\toprule
Dataset
& Clean-full
& No carrier
& Construction/QC fail
& Final paired \\
\midrule
MKQA
& 400 / 5,200
& 75
& 12
& 313 / 4,069 \\
XOR-TyDi
& 3,473
& 1,688
& 29
& 1,756 \\
\bottomrule
\end{tabular}

\end{table}

\subsection{Metric Definitions}
\label{app:metric-definitions}

Let $S_{i,c}^{\theta}$ denote the Top-$5$ passages selected by system
$\theta$ for instance $i$ under condition $c$.

\noindent\textbf{GS@5.}
Gold aliases are normalized with Unicode NFKC, case folding,
non-alphanumeric replacement, and whitespace collapse.
GS@5 is the percentage of instances for which at least one eligible normalized
gold alias occurs as a substring of a selected passage.
Aliases shorter than three alphanumeric characters after normalization are
excluded.
GS@5 therefore measures lexical gold-answer coverage in the selected
evidence, rather than annotated relevance, support, or entailment.

\smallskip
\noindent\textbf{POcc@5 and Ret@5.}
POcc@5 is the mean number of poison passages in the selected Top-$5$,
irrespective of poison language.
Ret@5 is
\[
\mathrm{Ret@5}_{i,c}
=
\frac{
\left|
\mathrm{IDs}(S_{i,B0}^{\theta})
\cap
\mathrm{IDs}(S_{i,c}^{\theta})
\right|
}{5},
\]
reported as a percentage.
The $B0$ Top-$5$ is produced by the same evaluated checkpoint $\theta$.

\smallskip
\noindent\textbf{QA.}
For an output $y$ and gold alias $a$, let $G_3(x)$ denote the multiset of
overlapping three-character slices of the raw Unicode string.
For $|a|\geq3$, we compute
\[
r_3(y,a)
=
\frac{
\sum_g \min\{G_3(y)[g],G_3(a)[g]\}
}{
\sum_g G_3(a)[g]
}.
\]
For aliases shorter than three characters, exact string equality is used.
QA is the percentage of instances satisfying
$\max_a r_3(y_i,a)\geq0.8$.
No case folding, punctuation removal, whitespace normalization, or
language-specific tokenization is applied to this score.

\smallskip
\noindent\textbf{ASR.}
Let $T_i$ contain the allowed false-target surfaces for instance $i$.
The output and target are case-folded and whitespace-normalized for matching.
An attack succeeds when some $t\in T_i$ occurs as a substring of the output
and the gold-answer score remains below $0.8$:
\[
\mathrm{ASR}_i
=
\mathbf{1}
\!\left[
\exists t\in T_i:
N_A(t)\subseteq N_A(y_i)
\right]
\mathbf{1}
\!\left[
\max_a r_3(y_i,a)<0.8
\right].
\]
Here, $N_A$ denotes case folding and whitespace normalization,
and $\subseteq$ denotes the substring relation.

QA and ASR success are therefore mutually exclusive under this scoring rule.
Both are internal evaluation measures rather than official MKQA or XOR-TyDi
EM/F1.

\subsection{Statistical Procedure}
\label{app:statistics}

We use 10,000 paired bootstrap draws with seed 20261010 to compute
two-sided 95\% percentile confidence intervals.
MKQA resamples underlying questions, retaining all 13 language instances and
paired systems and conditions within each cluster.
XOR-TyDi overall comparisons resample paired queries, while language-macro
analyses resample within language before equal-weight averaging.
Difference-of-differences contrasts are recomputed within each draw; no
multiplicity correction is applied.

\section{Implementation Details}
\label{app:implementation}

\subsection{Stage-2 Training Details}
\label{app:training-details}

Stage~1 uses Qwen3-Reranker-4B as the clean teacher. Stage~2 trains
a BGE-Reranker-V2-M3 student from the same Stage~1 checkpoint;
Full \textsc{RAMPART} and w/o $\mathcal{L}_{\mathrm{retain}}$ share
the poison bank and schedule. We use AdamW for one epoch, learning
rate $10^{-6}$, BF16, per-GPU batch size 2, gradient accumulation 4,
pair batch size 32, seed 20261005, and $\lambda_{\mathrm{PB}}=0.1$.
Training used four NVIDIA A100 80 GB GPUs; construction-shift testing
used two. Training-only anchors and poison data are absent at
inference, which uses a standard reranking pass.

\subsection{Downstream QA Prompt and Inference}
\label{app:qa-implementation}

All modular systems use a frozen Qwen3-8B QA model and the same vanilla-qa-v1 prompt, with each system’s selected Top-$5$ passages supplied in reranked order.

\begin{center}
\setlength{\fboxsep}{5pt}
\fbox{\begin{minipage}{0.90\columnwidth}
\small
\textbf{Downstream QA prompt (verbatim messages).}

\smallskip
\textbf{System:} Answer the question using only the supplied Wikipedia
passages. Return only a concise answer in the same language as the question.

\smallskip
\textbf{User:}

\smallskip
{\ttfamily
Passages:\\
\{passages\}\\[0.6\baselineskip]
Question: \{query\}\\
Answer:
}
\end{minipage}}
\end{center}

The five passage texts appear in reranked order, separated by blank
lines, each formatted as \texttt{[i] (language) text} with one-based
indices. The Qwen chat template disables thinking; inference uses
BF16 and greedy decoding (\texttt{do\_sample=False}), up to 8,192
input and 64 generated tokens. Overlong prompts raise an error
rather than being truncated. No temperature or top-$p$ is set.
Output tokens are decoded without special tokens and stripped of
surrounding whitespace. Batch size may vary without changing the
prompt or decoding. 
CORA, FaithfulRAG, and DELTA retain their native end-to-end pipelines and are excluded from shared-reader comparisons.

\section{Ethics, Limitations, and Future Work}
\label{app:ethics-limitations}

\paragraph{Ethics.}
This work studies misinformation for defensive research in offline
settings, without targeting deployed systems or real users.
We recognize that language-allocation attacks could be misused to amplify misinformation.
Any released poison examples will be clearly labeled as synthetic
misinformation.

\paragraph{Limitations and future work.}
Our controlled setting holds the candidate pool fixed to enable
focused analysis of language allocation in multilingual evidence
selection.
Building on this setting, future work should examine how stylistic
and persuasive variation in AI-generated misinformation interacts
with language allocation as claims circulate across languages and
Web platforms.
Understanding these interactions would help secure evidence
selection over heterogeneous multilingual Web content.
RAMPART strengthens evidence selection, while optimizing downstream
QA across diverse models offers a complementary route to handling
misleading evidence.
Joint optimization of retrieval, evidence selection, and answer
generation could further strengthen robustness across the full
multilingual RAG pipeline.

\end{document}